\documentclass[sigconf,nonacm]{acmart}
\AtBeginDocument{%
  \providecommand\BibTeX{{%
    Bib\TeX}}}

\usepackage{graphicx}
\usepackage{enumitem}
\usepackage{balance} 
\usepackage{amsmath}

\usepackage{booktabs}

\def\BibTeX{{\rm B\kern-.05em{\sc i\kern-.025em b}\kern-.08em
    T\kern-.1667em\lower.7ex\hbox{E}\kern-.125emX}}

\title{When at First You Don't Succeed: Detecting Error, Stage, \\ and Recovery in Successive Robot Failure}
\author{Maria Teresa Parreira}
\email{mb2554@cornell.edu}
\affiliation{
    \institution{Cornell University}
    \state{New York}
    \country{USA}
}

\author{Shannon Liu}
\affiliation{
    \institution{Cornell University}
    \state{New York}
    \country{USA}
}

\author{Wendy Ju}
\affiliation{
    \institution{Cornell University}
    \state{New York}
    \country{USA}
}
\email{wendyju@cornell.edu}

\begin{document}

%\tagpdfsetup{table/header-rows={1}}
%===============================================================================

\begin{abstract}
When robots make mistakes in interaction, users often react, and those reactions are a signal the robot can monitor. They are informative about the breakdown, and about the repair that follows. Using a dataset (N=24) in which a social robot fails to understand its user three times before acknowledging them, we train models on three tasks: 1) detection of ongoing error, 2) identification of which of the three errors is underway, and 3) detection of the recovery phase. Error detection generalizes to unseen participants (macro-F1 0.79), and performance is comparable across feature representations, leaving the choice between them to deployment constraints rather than accuracy. Error identification models perform poorly when classifying from absolute user behavioral state, but improve when features express change relative to the user's own earlier behavior. Finally, we find that a large share of recovery reactions are read as ongoing error, indicating that, to a cross-user model, the behavioral signature of failure persists past the robot repair rather than resolving with it. Together, these results argue for treating recovery as a detection target in its own right, and for representing successive failure as deviation from the user rather than as an absolute state.

\end{abstract}




\begin{teaserfigure}
    \centering
    \includegraphics[width=0.92\linewidth]{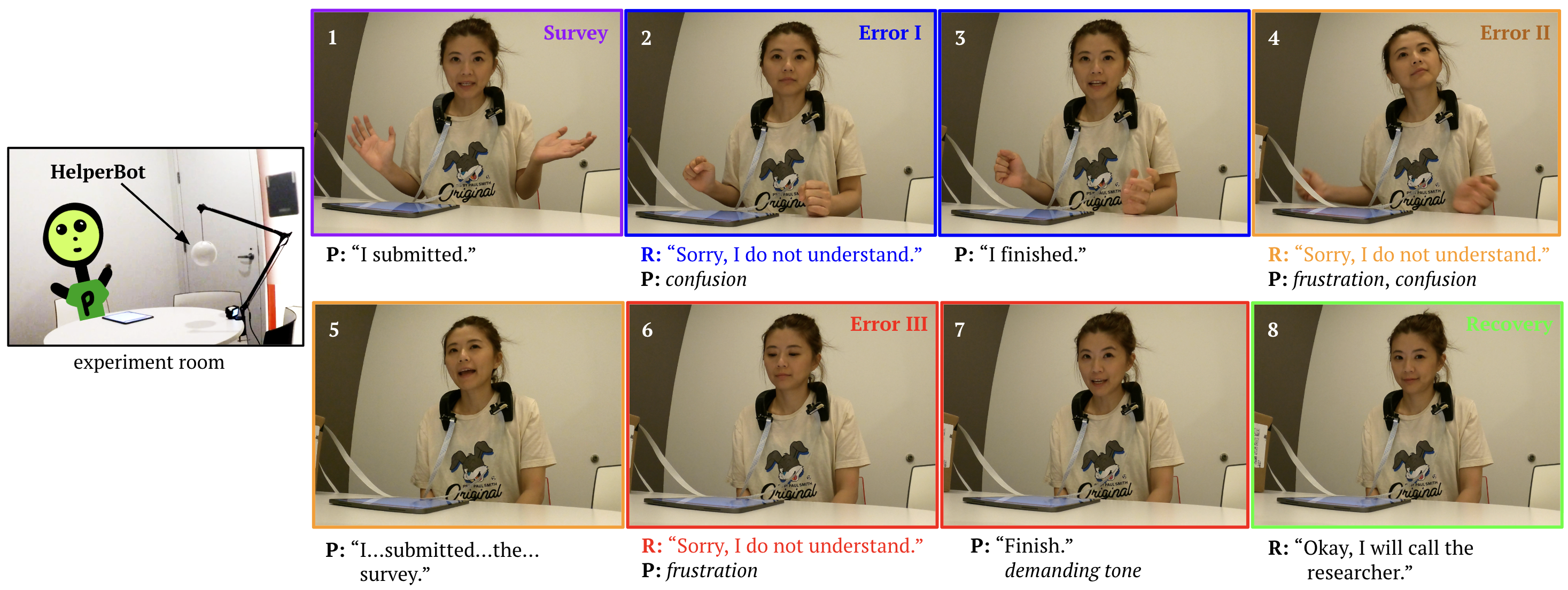}
    \caption{Setup and interaction vignette from {\protect\citet{liu2025successive}}. 
    Participants were instructed to complete a survey on a tablet and notify the robot verbally when finished. The robot failed to understand the participant three times in succession (Error I, II, III), before acknowledging them (Recovery). Adapted with permission. Code and data available in the \href{http://irl.tech.cornell.edu/successive-robot-failure/}{study repository}}
    \Description{Two-part figure. Left: a photograph of the experiment room, a small table with a tablet, a chair, and a white spherical robot labeled HelperBot mounted on an articulated arm, with a cartoon drawing of a round green robot face superimposed. Right: eight video stills of the same participant, a woman seated behind a table with a tablet, filmed from the robot's point of view, arranged in two rows of four and numbered 1 to 8. Colored borders group the stills into the five phases of the session: purple for Survey (still 1), blue for Error I (stills 2 and 3), orange for Error II (stills 4 and 5), red for Error III (stills 6 and 7), and green for Recovery (still 8). Under each still, a transcript line: 1, participant with open palms raised: ``I submitted.'' 2, robot: ``Sorry, I do not understand''; participant shows confusion. 3, participant gesturing: ``I finished.'' 4, robot: ``Sorry, I do not understand''; participant looks up and away, showing frustration and confusion. 5, participant, slowly: ``I\ldots submitted\ldots the\ldots survey.'' 6, robot: ``Sorry, I do not understand''; participant looks down, showing frustration. 7, participant, in a demanding tone: ``Finish.'' 8, robot: ``Okay, I will call the researcher.''; the participant's expression is neutral.}
    \label{fig:vignette}
\end{teaserfigure}
 %HRI-2027-teaser.pdf}!!!!!!!!!!!!!!! previous (i can alo extract as pdf)

\maketitle

%===============================================================================

\section{Introduction}
\label{sec:intro}

Robots make mistakes. When a robot drops an object or finds its path blocked, it can detect the failure from its own sensors. Conversational failure is harder to see. A social robot that misunderstands a user, or answers a question the user did not ask, often has no internal signal that anything went wrong, and carries on as if the interaction were going well. But the user notices these errors and, most importantly, reacts. Facial expression, gaze, posture, vocal tone, and the way an utterance is reformulated all shift when a robot fails~\cite{mirnig2017failure, giuliani2015systematic, kontogiorgos2021systematic}, and these signals require no sensing beyond the camera and microphone a social robot already carries~\cite{bremers2023bystander, bremers2024usingsocialcuesrecognize, spitale2024errhri2024challengemultimodal}.% As conversational robots become more prevalent in homes, hospitals, and public spaces, the ability to detect such failures without explicit user feedback becomes increasingly important for sustaining interaction and trust~\cite{2019morales, 2019sanne}.

 Reactions grow stronger when a robot fails more than once. Across successive errors, users move from confusion to frustration, and some stop interacting altogether~\cite{liu2025successive, spitale2023longitudinal, 2020stiber}. %Reactions to successive failure do not simply repeat---they escalate, over the course of an error instance and across instances. These reactions carry information not only about \textit{that} something went wrong, but about \textit{how far along} the breakdown has progressed. 
 In the field of Human-Robot Interaction (HRI), models already detect isolated robot errors from these signals across users~\cite{stiber2025roboterrorawarenesshuman, ravishankar2024zeroshot, cao2025err, spitale2024errhri2024challengemultimodal}, but each error is treated as an independent event rather than as one step in a breakdown that is still unfolding. The exception is \citet{pioldi2026repairbenchbenchmarkroboterror}, who model repeated failures as interdependent across sessions to evaluate the preferred repair strategy. Where successive failure has been modeled, it has been modeled within a person \cite{liu2025nerc}, leaving open whether the progression is legible in someone the model has never seen. 
 Similarly, little attention has been given to what happens after the breakdown. Once the robot attempts repair, how can it know whether that worked? Prior work studies what robots should do after failing~\cite{esterwood2022repair, honig2022taxonomy, patamia2025failures}, but not how a robot might tell, from the user, whether its repair succeeded.

We study both questions using the dataset of \citet{liu2025successive}, in which 24 participants told a social robot that they had finished a survey and the robot replied that it did not understand, three times in a row, before acknowledging them (\autoref{fig:vignette}). The interaction divides into five phases, and we define one cross-user generalization task for each: \textbf{detection}, whether an error is happening; \textbf{stage}, which of the three errors it is; and \textbf{recovery}, whether the user is in the phase after the acknowledgment. %All three are tested on participants the models have not seen. 
%For each we compare facial, acoustic, body-pose and utterance features, their combinations, and embeddings from a pretrained audio-visual model. We then ask a separate question of the same data: whether it helps to describe behavior not as it stands, but as a departure from how that same user behaved earlier in the session.

Each task answers a question a repairing robot has to settle from the user alone. Detecting that an error is underway transfers to unseen participants, and several feature modalities perform comparably, including pretrained embeddings, so the choice among them is governed by extraction cost rather than accuracy. Identifying which of the three errors is underway matters because a robot cannot infer it by counting its own utterances, as it does not know which of them the user experienced as failures. Perceiving stage may help recovery by mapping it onto a repair policy, for example, re-prompting after a first failure, changing strategy after a second and handing off to a person after a third, where Liu et al.~\cite{liu2025successive} report most abandonment. Stage is hard to read from absolute behavioral state but becomes readable when features express change relative to the user's own earlier behavior. Recovery, finally, is a detection target in its own right: the recovery phase is almost never confused with pre-failure behavior, yet a large share of it is classified as ongoing error, so a robot that treats its own acknowledgment as the end of a breakdown will overestimate how far it has recovered. As social robots move into homes, hospitals, and public spaces, they will fail in front of strangers, and repeatedly; the ability to read those reactions without per-user training is what separates a robot that can recover from one that keeps talking past its mistakes.

\section{Related Work}
\label{sec:relwork}
%Error detection in physical vs. social HRI — frame the gap CoRL readers don't know about
%Behavioral signals for robot awareness
%Foundation models for behavioral/affective understanding
%check if other fields talk about this
%also talk about the hancrafted feature sets and how they are commonly used. 

\textbf{Detecting robot errors from human social signals.} When robots fail, people respond with consistent behavioral cues --- facial expressions, gaze shifts, and vocal changes --- that carry detectable signal even in non-social contexts~\cite{mirnig2017failure, giuliani2015systematic,kontogiorgos2021systematic,bremers2024usingsocialcuesrecognize}. Prior work has demonstrated cross-user error detection from these cues across manipulation~\cite{stiber2023erroraware}, bystander~\cite{bremers2023bystander}, and conversational HRI settings~\cite{ravishankar2024zeroshot, spitale2024errhri2024challengemultimodal, cao2025err}. Top approaches rely on time-series classifiers~\cite{wachowiak2024errhri} and recurrent feature fusion~\cite{pramanick2024prisca}, using features extracted with tools such as OpenFace \cite{openface} (encoding facial expression, gaze, and head motion), openSMILE \cite{opensmile} (computing prosodic features from audio) and OpenPose \cite{openpose} (capturing body pose). Generalization across users remains difficult: \citet{bremers2023bystander} note that remote data collection via Prolific elicited more subdued and varied reactions, limiting cross-user transfer. Recent in-the-wild deployment similarly finds behavioral signals expressive but noisier outside controlled settings~\cite{stiber2026signalnoisehumanreactions}. Building on the dataset and findings of \citet{liu2025successive}, we ask how far this transfers when the failures are successive, and extend the question past the failure itself to the phase that follows it.

\textbf{Repair and recovery.} In conversational analysis, repair is treated as a two-party mechanism: the party who produced the breakdown acts, and recovery is assessed only in the following turn, by what the other party displays~\cite{albert2018repair, moore2024repair}. HRI has largely focused on generating adequate repair, the first half of this exchange. Work on repair strategy asks what a robot should do after failing and how that choice affects trust and willingness to continue~\cite{esterwood2022repair, romeo2025trust, honig2018understanding}, and recent work detects the corrections users themselves attempt when misunderstood~\cite{patamia2025failures, cao2025err}. The user's state \emph{after} the repair has received less attention. \citet{stiber2023erroraware} annotate error episodes with pre-error, during-error, reaction and post-error intervals, but the post-error interval is used to bound reactions rather than recognized in its own right. Closer to our work, \citet{pioldi2026repairbenchbenchmarkroboterror} model failures as interdependent across repeated trials and predict which recovery strategy a user would prefer; that prediction is supervised by post-interaction self-report and selects the robot's action, rather than reading from ongoing behavior whether a repair has landed. We treat the post-acknowledgment phase as a recognition target and ask what the user's behavior shows about it.

\textbf{Reading a person against their own behavior.} The same internal state is expressed differently by different people. This is the reason why personalized models tend to outperform generic ones in HRI affect recognition~\cite{rudovic2018personalized, shi2022toward} and why treating each subject as a separate domain narrows the person-independent gap in facial expression recognition~\cite{zeeshan2024subjectbaseddomainadaptationfacial}. These approaches adapt the model, and so need labeled data from each new person --- which a robot meeting a stranger does not have. 
A second strategy leaves the model fixed and changes what the features describe, referencing each observation to the same person's neutral or resting state. Prior literature reports person-specific normalization improves action unit detection~\cite{baltrusaitis2015personspecific}, and expression recognition is commonly framed as the residue left after a subject's neutral face is removed~\cite{haber2016feature, yang2018deexpression}. This is similar to methods of cross-subject decoding of physiological signals, where relative change transfers across people even when absolute values do not~\cite{li2026eeg}. Its standing difficulty is that a neutral reference is rarely available for an unseen person at test time~\cite{haber2016feature}. A successive-failure protocol supplies one, as the seconds before the first failure are unlabeled, require no calibration step, and give each participant their own reference. We evaluate features defined against it, and note that such baselines inflate results when the reference window overlaps the evaluation window~\cite{tognotti2026baseline}.
\section{Dataset and Methods}
\label{sec:methods}

%---------------------------------------------------------------
%\subsection{Successive-failure scenario}
%\label{subsec:scenario}

We use the dataset of \citet{liu2025successive}, collected under an exempt IRB protocol. No new data were collected. Participants completed a survey on a tablet and were told to notify \textit{HelperBot}, a NodBot robot\footnote{\url{https://infosci.cornell.edu/~reilee/NodBot/}}, aloud when finished, after which the robot would call the researcher back. HelperBot was operated via Wizard-of-Oz and followed a fixed script. It answered \textit{``Sorry, I do not understand''} to the participant's first three attempts (Error~I, II, III) and acknowledged the fourth (\textit{``Okay, I will call the researcher''}). Recording stopped right before the researcher re-entered the room, a few seconds after the acknowledgment, so the recovery phase is bounded by the experimenter's return rather than by the participant. The failures were scripted and unconditional, so what the data record is how people respond to a robot that keeps failing, not how effective their repair strategies are. Participants were debriefed afterwards. Interactions were recorded by a camera below the robot, capturing face, upper body, and speech.

\textbf{Participant Demographics. }Thirty participants completed the study. Six were excluded: three for missing footage, one who never addressed the robot, one for a protocol failure, and one whose reactions were dominated by an unrelated external distraction. The remaining 24 form the dataset. Fifteen identified as women, eight as men, and one as non-binary; ages ranged from 21 to 78 ($M=38.1$, $SD=18.3$). Participants came from 15 nationalities; 14 identified as White or European American, six as Asian or Asian American, one as Hispanic or Latino, one as Black or African American, and two described their identity in their own terms. Participants were compensated at USD~15 per hour. Sessions lasted $40.1 \pm 5.3$\,s.

\textbf{Annotations and Behavior. }\citet{liu2025successive} annotated the recordings and found that reactions escalate across the three errors: participants reformulated or simplified their prompts, slowed down and adopted demanding or interrogative tones, and showed confusion after the first two errors and increasing frustration by the third; response latency grew, and nine of their 26 participants stopped re-engaging altogether after Error~II or III. In a feature-level analysis, facial action units associated with frustration (AU04, AU06, AU14, AU23) differed between Errors~II and III but not between I and II. \citet{liu2025nerc} then showed that these reactions are learnable \textit{within} a person: models trained and tested on the same participant reached F1\,=\,0.92 for error detection and 0.80 for identifying the error stage. Neither work systematically characterized what participants do after the acknowledgment, nor whether any of this transfers to a participant the model has not seen.

%---------------------------------------------------------------
\subsection{Tasks and labels}
\label{subsec:tasks}

Every session has the same five contiguous phases: survey $\rightarrow$ Error~I $\rightarrow$ Error~II $\rightarrow$ Error~III $\rightarrow$ recovery. Frames are labeled by phase; each error phase starts at the robot's failing utterance and ends at the next one, and the recovery phase runs from the robot's final utterance to the end of the recording. %Since a deployed robot knows when it has spoken, the phase boundaries are available to it; what it lacks is any signal from the user's side about which phase the \textit{user} is in. 
We define three cross-user tasks over these phases:

\begin{description}[labelsep=0.4em, wide=0pt, font=\bfseries, itemsep=0.1em, parsep=0.2em]
%\begin{description}
\item[Detection.] \textit{Is an error underway?} Survey frames vs.\ frames from any of the three error phases (binary).
\item[Stage.] \textit{Which error is it?} Survey / Error~I / Error~II / Error~III (multiclass).
\item[Recovery.] \textit{Has the breakdown resolved?} We evaluate the hard contrast, error phases vs.\ recovery phase, and a three-class version, survey / error / recovery, in which recovery competes with both neighbors (binary/multiclass).
\end{description}

The recovery phase is deliberately its own class rather than a second instance of ``no error''. The survey and the recovery are both error-free by the robot's account, but they are separated by three successive robot errors. A preliminary check confirmed that they are also behaviorally distinct: a leave-one-participant-out logistic regression on per-second embeddings separated survey from recovery frames (AUC\,=\,0.88) more easily than it separated error from non-error frames (AUC\,=\,0.68). %Pooling the two would define ``no error'' as two different states, so detection and stage exclude the recovery phase, and recovery makes it the target.

At 100\,fps (\autoref{subsec:features}), the dataset holds 96{,}253 frames; the recovery phase is 22{,}420 of them (23\%). Detection therefore uses 73{,}833 frames at 34\%/66\% survey/error; stage uses the same frames at roughly 34/18/22/25\% across survey, Error~I, II and III; recovery uses 68\%/32\% error/recovery in the binary version and 26/50/23\% survey/error/recovery in the three-class version. %Per-fold distributions are in the supplementary material.

%---------------------------------------------------------------
\subsection{Features}
\label{subsec:features}

All inputs describe the participant. The robot's utterances are removed from the audio track before any acoustic feature or embedding is computed, using speaker diarization (Pyannote) to locate and silence them. \autoref{tab:features} summarizes the input modalities.

\begin{table}[t]
\centering
\caption{Input modalities.}
\label{tab:features}
\small
\begin{tabular}{@{}llcl@{}}
\toprule
 & \textbf{Modality} & \textbf{Dim.} & \textbf{Source} \\
\midrule
F & Facial AUs + gaze & 43 & OpenFace~2.0~\cite{openface} \\
A & Acoustic (participant turns) & 25 & openSMILE eGeMAPS~\cite{opensmile} \\
P & Upper-body pose & 24 & OpenPose~\cite{openpose} \\
T & Utterance content & 512 & CLIP text encoder~\cite{clip} \\
C & Utterance change & 1 & cosine between consecutive T \\
G & Audio-visual embedding & 128--3072 & Gemini Embedding~2~\cite{gemini_embedding2} \\
\bottomrule
\end{tabular}
\end{table}

\paragraph{Engineered features.} Facial action-unit intensities and gaze vectors (F), upper-body keypoints (P), and eGeMAPS acoustic descriptors on participant speech (A) follow the toolchain of prior HRI error-detection work~\cite{cao2025err,spitale2024errhri2024challengemultimodal, liu2025nerc}. Utterance content (T) is a CLIP embedding of the participant's transcribed prompt, held constant across the frames of that utterance, and utterance change (C) is the cosine distance between consecutive prompts, capturing reformulation and repetition. Video features are extracted at 30\,fps and audio at a 10\,ms hop; all are aligned by linear interpolation to a common 100\,fps grid set by the audio frame rate, then aggregated into sliding windows (1--30 frames, stride 1--10) by mean, mode, or last frame, with windowing treated as a hyperparameter. We also evaluate three feature-selected subsets used in comparable work: a random-forest-importance set (22 features)~\cite{wachowiak2024errhri}, a univariate-F-test set (10)~\cite{schiffmann2025classificationusersatisfactionhri}, and a behaviorally curated set (31) encoding gaze shifts, postural zones, acoustic deltas, response latency and repetition~\cite{patamia2025failures}. We also tried two automated time-series descriptor sets computed on the curated features (catch22~\cite{catch22} and tsfresh~\cite{tsfresh}), PCA-reduced inputs retaining 90\% of variance, and window statistics (mean, standard deviation, minimum, maximum) in place of raw values. None of these exceeded the feature sets above; full feature lists and their results are in the supplementary material.

\paragraph{Pretrained audio-visual embeddings.} We embed each consecutive one-second clip of the recording (480p, 30\,fps) with Gemini Embedding~2, in two variants: video only, and video with the participant's speech, at 128, 256, 768 and 3072 dimensions. Embeddings are $L_2$-normalized and $z$-scored per dimension. Because these embeddings are constant within a second, G-based models effectively operate at 1\,Hz.

\paragraph{Relative features.} The features above describe a participant's state in absolute terms, against the population. Because reactions to successive failure are described as escalating~\cite{liu2025successive}, and prior work has argued for modeling repeated failures as an accumulating history rather than as independent events~\cite{pioldi2026repairbenchbenchmarkroboterror}, we also test whether describing the same features \textit{relative to that participant's own earlier behavior} transfers better. From the 1\,Hz feature stream (any modality above) and a window of $w \in \{1,2,3,5\}$\,s, we compute:\textit{current}, the window mean; $\Delta_{\text{base}}$, current minus the mean of the participant's first $b \in \{2,3,5\}$\,s of the session; $\Delta_{\text{prev}}$, current minus the previous window; and \textit{drift}, current minus the running mean of all previous windows.%; and \textit{step}, the $L_2$ distance from the previous window. 
Each block can be switched off, so ``current only'' reproduces an absolute-state model on the same pipeline. $\Delta_{\text{base}}$ uses the test participant's own first seconds, unlabeled: a robot can obtain it by observing for a few seconds before it starts predicting, but it is a form of per-user calibration and we report it as such. Both drift and $\Delta_{\text{base}}$ are anchored to the start of the session, so in \autoref{subsec:eval} we also test what happens when that start is not known exactly.

%---------------------------------------------------------------
\subsection{Models}
\label{subsec:models}

We test a wide set of model architectures across the three tasks. \textbf{Window-level classifiers} treat each window independently: random forest, linear models trained by SGD, SVM, MLP, and $k$-NN. \textbf{Sequence models} (GRU, LSTM, Transformer) consume up to 3\,s of preceding windows with early, intermediate or late fusion across modalities; sequences are left-padded so that every second of a session receives a prediction and all models are scored on the same frames. \textbf{Relative-feature models} apply logistic regression, SGD, random forest or an MLP to the relative features. %As a recurrent counterpart to the relative features we also train a \textbf{session-level recurrent model} in which a window encoder (GRU, LSTM, RNN, bidirectional variants, or mean pooling) feeds a session encoder (GRU, LSTM, RNN) that carries state causally across the whole session; its role in the results is as a control (\autoref{subsec:eval}). 
We additionally evaluated a frame-based CNN on raw video (BADNet~\cite{bremers2023bystander}), the random-convolution classifier MiniRocket~\cite{minirocket}, four time-series architectures from the \texttt{tsai} library (LSTM-FCN, GRU-FCN, InceptionTime, gMLP)~\cite{tsai}, and majority-vote and weighted ensembles of per-modality models. None exceeded the families above; their configurations, together with all sweep grids and run counts, are in the supplementary material.

%---------------------------------------------------------------
\subsection{Evaluation}
\label{subsec:eval}

\paragraph{Cross-validation.} All results use 5-fold participant-level cross-validation (60/20/20 train/validation/test by participant, fixed seed), so no participant contributes to both training and test. Hyperparameters are selected on the validation folds by random search (Weights \& Biases~\cite{wandb}; grids and run counts per condition in the supplementary material). For the window-level classifiers, training folds are rebalanced with SMOTE~\cite{chawla2002smote}, applied after windowing and aggregation to the window-level feature vectors of training participants only; validation and test folds are never resampled, and the sequence and relative-feature models use no resampling. 

\paragraph{Metrics and their unit.} Frames at 100\,fps are highly autocorrelated, so scoring them would treat near-duplicate rows as independent and understate uncertainty. We therefore score at the level of one second of interaction, with model outputs within a second reduced by majority vote (labels) or mean (probabilities), and all metrics are computed over seconds.
%\paragraph{Metrics and their unit.} We score at the level of one second of interaction, using majority vote (labels) or mean (probabilities), and all metrics are computed over seconds.
We report macro-averaged F1 as the primary metric, with area under the ROC curve (macro one-vs-rest) and the false-negative rate on the error class (or on the recovery class, for recovery) as secondary metrics, as mean over the five folds. Uncertainty is given as a 95\% confidence interval from 1{,}000 bootstrap resamples of \textit{participants}.% Because the best of a large random search is optimistically biased, each reported best configuration is accompanied by the median and top-five mean over all runs in the same condition.

%%%%%%%%%%%%%%%%%%%%%%%CHANGES%%%%%%%%%%%%%%%%%%%%%%% recovery delay: computation spelled out
\paragraph{Recovery delay.} For the recovery task, we also ask how long the failure signature persists after the robot's acknowledgment. We take a binary recovery model (error vs.\ recovery) and, for each held-out participant, compute the probability of the recovery class for each second of the recovery phase, by averaging the model's outputs over the rows that fall within that second. Starting from the first second of the phase, the \emph{recovery delay} is the first second $t$ at which this probability exceeds 0.5 at $t$, $t{+}1$ and $t{+}2$ (three consecutive seconds); the three-second requirement discards isolated flips. Participants whose probability never stays above 0.5 for three seconds before the recording ends are counted as never recovering. We also record, per participant, the fraction of recovery-phase seconds classified as error, i.e., with probability at or below 0.5. We report the median delay across participants, the number who never cross, and the mean fraction still classified as error. Because the analysis requires stored per-second probabilities, the best binary recovery configuration of \autoref{tab:recovery} and the best configuration without embeddings were retrained for this purpose with the same folds and hyperparameters. Participants who never cross before the recording ends are censored by the experimenter's return; a check of the run-length rule at two and four seconds is in the supplementary material.

\paragraph{Matched comparison and controls.} Because the relative pipeline averages over 5\,s windows while the absolute models of \autoref{tab:ablation} use 0.01--0.3\,s windows, we compare absolute and relative features on the same pipeline: the best relative configuration of each task retrained with only the \textit{current} block (absolute state on identical windows), then with the change blocks added, three seeds each. Because the phases always occur in the same order at roughly the same times, we also check that the relative features read behavior rather than session position, with four controls on the same configuration: inputs replaced by Gaussian noise with sessions, windows, labels and folds unchanged; labels cyclically shifted within each session by at least 5\,s with real features kept; seconds shuffled within each phase before windowing; and a random 0--5\,s or 0--10\,s prefix removed from every session, in training and test, so the model no longer knows where the session began. Details and per-seed values are in the supplementary material.
\section{Results}
\label{sec:results}

Prior per-user models~\cite{liu2025nerc} establish the ceiling available with user-specific calibration: F1\,=\,0.924 for detection and F1\,=\,0.800 for stage. All results below are cross-user, on participants no model has seen. We report macro-averaged F1 over seconds as the primary metric, with macro one-vs-rest AUC and the false-negative rate on the positive class (error, or recovery for the recovery tasks) as secondary, each as the mean over five participant-disjoint folds; 95\% confidence intervals come from 1{,}000 bootstrap resamples of participants.  Because the best of a large random search is optimistically biased, the supplementary material reports, for every cell, the median over all runs in that cell, the number of runs, FNR and confidence intervals. Supplementary video shows an example of an interaction from \citet{liu2025successive}.

%%% ===========================================================================
%%% [MAIN] 5.1 Detection and stage
%%% ===========================================================================
\subsection{Detection and Stage}
\label{subsec:detection}

Table~\ref{tab:ablation} reports detection and stage identification for each input set, from single modalities through their fusions to the pretrained embeddings alone and in combination with engineered features; Table~\ref{tab:recovery} does the same for the two recovery tasks, and Table~\ref{tab:relative} compares absolute and relative features. Each row is the best run for that input set over the random search, with the corresponding full tables in the supplementary material.

\begin{table}[t]
\centering
\caption{Cross-user detection and stage, best run per input set (F1 as mean\,$\pm$\,SD over five participant-disjoint folds, second-level). F=facial AUs+gaze, A=acoustic, P=pose, T=utterance content (CLIP), C=utterance change, G=Gemini Embedding~2; the subscript on G gives the embedding dimensionality and [video]/[vid+aud] whether the embedding included the participant's speech. $\star$: best-scoring non-embedding combination outside the enumerated sets. Uniform-random baseline: binary F1\,$\approx$\,0.49, 4-class F1\,$\approx$\,0.25. Best per task in \textbf{bold}. }
\label{tab:ablation}
\small
\setlength{\tabcolsep}{3.5pt}
\begin{tabular}{@{}l l cc@{}}
\toprule
\textbf{Inputs} & \textbf{Model} & \textbf{F1\,$\pm$\,SD} & \textbf{AUC} \\
\midrule
\multicolumn{4}{@{}l}{\textit{Detection (binary)}} \\
F & RF & 0.735\,$\pm$\,0.036 & 0.799 \\  % volcanic-sweep-47 :: facial
A & SGD & 0.723\,$\pm$\,0.087 & 0.803 \\  % desert-sweep-285 :: audio
P & GRU & 0.724\,$\pm$\,0.099 & 0.799 \\  % bright-sweep-21 :: pose
T & SGD & 0.482\,$\pm$\,0.049 & 0.630 \\  % driven-sweep-320 :: text
C & SGD & 0.487\,$\pm$\,0.055 & 0.606 \\  % desert-sweep-123 :: cosine
F+A & RF & 0.760\,$\pm$\,0.056 & 0.796 \\  % good-sweep-198 :: facial_audio
F+A+P & SGD & 0.725\,$\pm$\,0.074 & 0.797 \\  % zesty-sweep-657 :: pose_facial_audio
F+A+P+T & RF & 0.775\,$\pm$\,0.024 & 0.851 \\  % eager-sweep-90 :: pose_facial_audio_text
F+A+P+C & RF & 0.761\,$\pm$\,0.049 & 0.828 \\  % glorious-sweep-75 :: pose_facial_audio_cosine
G$_{3072}$ [video] & RF & 0.779\,$\pm$\,0.067 & 0.829 \\  % fanciful-sweep-126 :: gemini
G$_{3072}$ [vid+aud] & RF & 0.769\,$\pm$\,0.047 & 0.853 \\  % easy-sweep-51 :: gemini
F+A+P+T+G$_{128}$ [video] & Transf. & 0.771\,$\pm$\,0.045 & 0.828 \\  % gentle-sweep-20 :: pose_facial_audio_text_gemini
F+P+T+G$_{3072}$ [vid+aud] & RF & \textbf{0.789\,$\pm$\,0.051} & 0.853 \\  % iconic-sweep-99 :: pose_facial_text_gemini
\midrule
\multicolumn{4}{@{}l}{\textit{Stage (4-class)}} \\
F & RF & 0.412\,$\pm$\,0.069 & 0.675 \\  % lyric-sweep-189 :: facial
A & SGD & 0.417\,$\pm$\,0.029 & 0.680 \\  % denim-sweep-296 :: audio
P & RF & 0.419\,$\pm$\,0.045 & 0.678 \\  % denim-sweep-204 :: pose
T & RF & 0.292\,$\pm$\,0.058 & 0.587 \\  % pretty-sweep-179 :: text
C & Transf. & 0.230\,$\pm$\,0.011 & 0.583 \\  % amber-sweep-74 :: cosine
F+A & SGD & 0.440\,$\pm$\,0.090 & 0.709 \\  % major-sweep-724 :: facial_audio
F+A+P & SGD & 0.452\,$\pm$\,0.081 & 0.710 \\  % stoic-sweep-33 :: pose_facial_audio
F+A+P+T & SGD & \textbf{0.469\,$\pm$\,0.051} & 0.697 \\  % still-sweep-128 :: pose_facial_audio_text
F+A+P+C & SGD & 0.441\,$\pm$\,0.081 & 0.709 \\  % different-sweep-474 :: pose_facial_audio_cosine
F+T $\star$ & SGD & \textbf{0.469\,$\pm$\,0.050} & 0.695 \\  % true-sweep-651 :: facial_text
G$_{768}$ [video] & MLP & 0.392\,$\pm$\,0.048 & 0.676 \\  % morning-sweep-286 :: gemini
G$_{768}$ [vid+aud] & MLP & 0.409\,$\pm$\,0.055 & 0.679 \\  % neat-sweep-212 :: gemini
F+A+P+T+G$_{128}$ [video] & MLP & 0.420\,$\pm$\,0.038 & 0.680 \\  % unique-sweep-249 :: pose_facial_audio_text_gemini
F+P+T+G$_{256}$ [vid+aud] & MLP & 0.450\,$\pm$\,0.044 & 0.714 \\  % twilight-sweep-3 :: pose_facial_text_gemini
\bottomrule
\end{tabular}
\end{table}

\textbf{Detection generalizes to unseen participants, and no representation is decisive.} The best configuration reaches F1\,=\,0.789 (AUC\,=\,0.853), combining facial, pose and utterance features with a video+audio embedding (F+P+T+G$_{3072}$); it uses no acoustic feature block, although its embedding includes the participant's speech. The spread across representations is small relative to the uncertainty: the best combination without embeddings (F+A+P+T) reaches 0.775 and the best embedding alone (G$_{3072}$ [video]) 0.779, with most multimodal inputs between 0.72 and 0.79.
%%% [MOVED TO DISCUSSION — see 06_discussion_ADDITIONS.tex] The practical reading is that the choice between a 43-dimensional facial feature vector and a 3072-dimensional pretrained embedding is not an accuracy decision in this setting; it is a decision about extraction cost, latency and privacy.
%%% [ORIGINAL, kept] 
%\textbf{Detection generalizes to unseen participants, and no representation is decisive.} The best configuration reaches F1\,=\,0.789 (AUC\,=\,0.853), combining facial, pose and utterance features with a video+audio embedding (F+P+T+G$_{3072}$); it uses no acoustic feature block, although its embedding does see the participant's speech. But the spread across representations is small, %relative to the uncertainty: the best combination without embeddings (F+A+P+T) reaches 0.775 and the best embedding alone (G$_{3072}$ [video]) 0.779, and the 95\% confidence intervals of all three overlap substantially ([0.67,\,0.87], [0.68,\,0.87], [0.70,\,0.87]). 
%with most modalities falling between 0.72 and 0.79. %The practical reading is that the choice between a 43-dimensional facial feature vector and a 3072-dimensional pretrained embedding is not an accuracy decision in this setting; it is a decision about extraction cost, latency and privacy. -------- TO DO: MOVE TO DISCUSSION

\textbf{Two inputs carry a clear signal on their own, and two do not.} Face, acoustics and pose each reach F1\,$\approx$\,0.72--0.74 alone. Utterance content (T) and utterance change (C) do not: at F1\,=\,0.482 and 0.487 with FNR above 0.69, both sit at chance for a binary task. What people \textit{say} when a robot fails, as encoded by a CLIP text embedding of the transcript, does not separate error from non-error cross-user, while how they look and sound does. This could also be explained by the fact that participants would often use repetition when responding to each error.

\textbf{Stage identification remains hard from absolute behavioral state.} The ceiling is F1\,=\,0.469, reached independently by F+A+P+T and by F+T alone (both SGD), against a uniform-random baseline of F1\,$\approx$\,0.25 and a within-user ceiling of 0.800. Adding modalities helps monotonically up to F+A+P+T (though F+T alone ties it), and the best embedding combination does not exceed it (F+P+T+G$_{256}$, 0.450). AUC reaches 0.714 while F1 stays at 0.45, indicating the models rank stages better than they name them —consistent with the finding of~\citet{liu2025successive} that frustration-linked action units separate Error~II from III but not I from II. %Section~\ref{subsec:relative} shows that this ceiling is a property of the \textit{framing} of the features, not of the modalities.

%%% ===========================================================================
%%% [MAIN] 5.2 Recovery
%%% ===========================================================================
\subsection{Recovery}
\label{subsec:recovery}

\begin{table}[t]
\centering
\caption{Cross-user recovery, best run per input set. Binary contrasts error against the recovery phase; the three-class version adds the pre-failure survey, so recovery competes with both neighbors. Notation as in Table~\ref{tab:ablation}. Uniform-random baseline: binary F1\,$\approx$\,0.48, 3-class F1\,$\approx$\,0.32. }
\label{tab:recovery}
\small
\setlength{\tabcolsep}{3.5pt}
\begin{tabular}{@{}l l cc@{}}
\toprule
\textbf{Inputs} & \textbf{Model} & \textbf{F1\,$\pm$\,SD} & \textbf{AUC} \\
\midrule
\multicolumn{4}{@{}l}{\textit{Recovery (binary)}} \\
F & RF & 0.695\,$\pm$\,0.023 & 0.785 \\  % noble-sweep-74 :: facial
A & k-NN & 0.694\,$\pm$\,0.058 & 0.756 \\  % leafy-sweep-421 :: audio
P & Transf. & 0.688\,$\pm$\,0.043 & 0.770 \\  % pretty-sweep-106 :: pose
T & RF & 0.500\,$\pm$\,0.026 & 0.654 \\  % dashing-sweep-4 :: text
C & SGD & 0.500\,$\pm$\,0.034 & 0.655 \\  % icy-sweep-149 :: cosine
F+A & RF & 0.696\,$\pm$\,0.034 & 0.758 \\  % resilient-sweep-41 :: facial_audio
F+A+P & RF & 0.731\,$\pm$\,0.015 & 0.810 \\  % fluent-sweep-21 :: pose_facial_audio
F+A+P+T & RF & 0.711\,$\pm$\,0.031 & 0.811 \\  % crimson-sweep-151 :: pose_facial_audio_text
F+A+P+C & Transf. & 0.730\,$\pm$\,0.046 & 0.808 \\  % dark-sweep-52 :: pose_facial_audio_cosine
G$_{3072}$ [video] & RF & 0.662\,$\pm$\,0.050 & 0.718 \\  % polished-sweep-141 :: gemini
G$_{768}$ [vid+aud] & MLP & 0.709\,$\pm$\,0.063 & 0.801 \\  % solar-sweep-142 :: gemini
A+P+G$_{768}$ [video] & RF & 0.719\,$\pm$\,0.041 & 0.798 \\  % smart-sweep-9 :: pose_audio_gemini
F+A+P+G$_{128}$ [vid+aud] & RF & \textbf{0.735\,$\pm$\,0.034} & 0.847 \\  % splendid-sweep-136 :: pose_facial_audio_gemini
\midrule
\multicolumn{4}{@{}l}{\textit{Recovery (3-class)}} \\
F & RF & 0.621\,$\pm$\,0.061 & 0.773 \\  % tough-sweep-142 :: facial
A & RF & 0.628\,$\pm$\,0.013 & 0.792 \\  % giddy-sweep-4 :: audio
P & RF & 0.629\,$\pm$\,0.049 & 0.779 \\  % dainty-sweep-47 :: pose
T & RF & 0.311\,$\pm$\,0.040 & 0.598 \\  % rose-sweep-128 :: text
C & SGD & 0.286\,$\pm$\,0.023 & 0.594 \\  % vague-sweep-238 :: cosine
F+A & RF & 0.646\,$\pm$\,0.042 & 0.808 \\  % jumping-sweep-249 :: facial_audio
F+A+P & RF & 0.653\,$\pm$\,0.034 & 0.825 \\  % volcanic-sweep-232 :: pose_facial_audio
F+A+P+T & RF & 0.655\,$\pm$\,0.021 & 0.841 \\  % dark-sweep-265 :: pose_facial_audio_text
F+A+P+C & RF & 0.649\,$\pm$\,0.032 & 0.797 \\  % deft-sweep-94 :: pose_facial_audio_cosine
G$_{3072}$ [video] & RF & 0.577\,$\pm$\,0.065 & 0.776 \\  % jumping-sweep-20 :: gemini
G$_{3072}$ [vid+aud] & RF & 0.627\,$\pm$\,0.061 & 0.841 \\  % rare-sweep-216 :: gemini
F+A+P+T+G$_{256}$ [video] & RF & 0.646\,$\pm$\,0.050 & 0.827 \\  % generous-sweep-216 :: pose_facial_audio_text_gemini
F+A+P+G$_{768}$ [vid+aud] & RF & \textbf{0.682\,$\pm$\,0.026} & 0.836 \\  % valiant-sweep-280 :: pose_facial_audio_gemini
\bottomrule
\end{tabular}
\end{table}

The recovery phase is detectable: F1\,=\,0.735 against the error phases, and 0.682 in the harder three-class setting where it competes with the pre-failure survey as well.% As in detection, T and C alone sit at chance (both F1\,=\,0.500), and the ordering of the other inputs is much the same. The interesting result is not the headline number but the structure of the errors that remain.

\textbf{Embeddings that include the participant's speech outperform video-only embeddings. } Used alone, the video+audio embedding scores higher on stage (0.392 vs 0.409 at 768-D) and on both recovery tasks (0.662 vs 0.709; 0.577 vs 0.627). The consistent direction suggests the vocal channel carries error-relevant information that the visual stream does not duplicate.

\begin{table}[t]
\centering
\caption{Confusion matrix of the best three-class recovery model (F+A+P+G$_{768}$ [vid+aud]), at the second level and pooled over the five test folds (964 seconds, 24 participants). Rows are true phases, columns predicted phases; each row is normalized, so the diagonal is per-class recall.}
\label{tab:confusion}
\small
\setlength{\tabcolsep}{5pt}
\begin{tabular}{@{}l ccc@{}}
\toprule
\textbf{True} $\downarrow$ \; \textbf{Predicted} $\rightarrow$ & \textbf{survey} & \textbf{error} & \textbf{recovery} \\
\midrule
survey   & 0.628 & 0.368 & 0.004 \\
error    & 0.106 & 0.764 & 0.130 \\
recovery & 0.067 & \textbf{0.318} & 0.615 \\
\bottomrule
\end{tabular}
\end{table}

\textbf{Recovery is rarely mistaken for the pre-failure baseline, but often for ongoing error.} Table~\ref{tab:confusion} gives the confusion matrix of the best three-class model, with each second of the held-out sessions assigned to one predicted phase. It shows an asymmetry: pre-failure seconds are almost never labeled recovery ($<$1\%), and recovery seconds are labeled pre-failure in only 7\%, but nearly a third of recovery seconds (32\%) are labeled as ongoing error. After the robot acknowledges the user, the user's behavior does not return to how it looked before the first failure; what it still resembles is the failure itself. %Recovery is accordingly the weakest of the three classes (recall 0.62, against 0.76 for error), which the macro-F1 of 0.68 conceals.

%%%%%%%%%%%%%%%%%%%%%%%CHANGES%%%%%%%%%%%%%%%%%%%%%%% recovery delay: table added, paragraph rewritten around it
\begin{table}[t]
\centering
\caption{Recovery delay for two binary recovery models (procedure in \autoref{subsec:eval}). ``Crosses'': participants whose recovery probability stays above 0.5 for three consecutive seconds within the recovery phase; the remainder never do. Delay is the median over participants who cross, with interquartile range. ``Still error'': mean over all participants of the fraction of recovery-phase seconds classified as error. The recovery phase lasts about 10\,s.}
\label{tab:decay}
\small
\setlength{\tabcolsep}{5pt}
\begin{tabular}{@{}l c c c c@{}}
\toprule
\textbf{Model} & \textbf{F1} & \textbf{Crosses} & \textbf{Delay, med (IQR)} & \textbf{Still error} \\
\midrule
F+A+P+G$_{128}$ [v+a] (best) & 0.725 & 22 / 24 & 5.0\,s (3--6) & 47\% \\
F+A+P+C                      & 0.716 & 20 / 24 & 4.0\,s (2--5) & 42\% \\
\bottomrule
\end{tabular}
\end{table}

\textbf{The delay is measurable.} \autoref{tab:decay} reports how long after the robot's acknowledgment each model first sustains a recovery prediction. For the best recovery model, 22 of 24 participants reach that point, at a median of 5\,s into a phase that lasts about 10\,s; two are still read as in error when the recording ends; across participants, 47\% of recovery-phase seconds are classified as error. The model without embeddings gives the same picture. Requiring two or four consecutive seconds instead of three changes how many participants cross (23 and 17) but not the median delay or the fraction still read as error (supplementary material). A robot that treats its own acknowledgment as the end of the breakdown would, on this evidence, be wrong for roughly the first half of what follows it.

%%% ===========================================================================
%%% [MAIN] 5.3 Relative features + noise control
%%% ===========================================================================
\subsection{Describing Behavior Relative to the User}
\label{subsec:relative}

The features so far describe a participant's state against the population. Section~\ref{subsec:features} defines an alternative in which the same 1\,Hz features are expressed relative to that participant's own earlier behavior. \autoref{tab:relative} compares the two on the same pipeline; the controls of \autoref{subsec:eval} are summarized below and reported in full in the supplementary material.

\begin{table}[t]
\centering
\caption{Absolute versus relative features on the same pipeline: the best relative configuration of each task retrained with only the \textit{current} block, then with the change blocks (5\,s windows, 2\,s stride, same modalities and folds; mean over three seeds). The first row repeats the best absolute-state result of \autoref{tab:ablation} (0.01--0.3\,s windows) for reference.}
\label{tab:relative}
\small
\setlength{\tabcolsep}{4pt}
\begin{tabular}{@{}l cc@{}}
\toprule
\textbf{Features} & \textbf{Detection} & \textbf{Stage} \\
\midrule
Absolute, best of \autoref{tab:ablation}       & 0.789 & 0.469 \\
\midrule
Absolute (\textit{current} only), 5\,s windows & 0.676 & 0.458 \\
$\Delta_{\text{prev}}$ + drift                  & 0.673 & \textbf{0.620} \\
$\Delta_{\text{prev}}$ + drift + $\Delta_{\text{base}}$ & \textbf{0.959} & 0.618 \\
\bottomrule
\end{tabular}
\end{table}

\textbf{Expressing features as change relative to the user raises stage identification from F1\,=\,0.46 to 0.62 on identical windows.} Absolute state on the relative pipeline's 5\,s windows scores 0.458, matching the best absolute model of \autoref{tab:ablation}, so window length explains none of the gain; change relative to the previous window and to the running mean raises stage to 0.620, and the own-baseline term, which requires observing the user for a few unlabeled seconds first, adds nothing further. The gain survives the controls of \autoref{subsec:eval}: with real features but shifted labels the model falls to chance (0.251), below what noise with intact structure yields (0.337); shuffling seconds within each phase costs 0.03 (0.589); and with the session start unknown to within 5\,s, relative features still lead absolute state by 0.21 (0.597 vs.\ 0.391), and by 0.11 at 10\,s. Behavior therefore carries stage information beyond session position, provided the model knows roughly when the interaction began, which a robot observing the user from the start does. For detection, the change blocks add nothing (0.676 to 0.673), the whole gain to 0.959 comes from the own-baseline term, and it falls to 0.717 and 0.575 under 5\,s and 10\,s onset uncertainty, near its label-shift floor (0.567). We read it as own-baseline calibration from a window known to precede the first failure, not as evidence that relative features help detection. Reframing the same features as deviation from the user's own earlier behavior buys more for stage identification than any modality or fusion choice in \autoref{tab:ablation} did, without introducing a new sensor.

%%% ===========================================================================
%%% [MAIN] 5.4 Best configurations
%%% ===========================================================================
\subsection{Best Configurations}
\label{subsec:best}

\begin{table*}[t]
\centering
\caption{Best cross-user configuration (single highest-scoring run for its task) per task, as $M \pm SD$ over five folds with 95\% participant-bootstrap intervals. Window/stride in frames on the 100\,Hz grid, except the two relative-feature rows, whose windows are in seconds. $^\dagger$These two rows are on the relative-feature pipeline; their $\pm$ is the second-level participant-bootstrap SD, because per-fold values are logged only at frame level for that arm.}
\label{tab:best_models}
\small
\setlength{\tabcolsep}{4pt}
\begin{tabular}{@{}l p{6.5cm} ccccc@{}}
\toprule
\textbf{Task} & \textbf{Configuration} & \textbf{F1} & \textbf{SD} & \textbf{95\% CI} & \textbf{AUC} & \textbf{FNR} \\
\midrule
\textbf{Detection}
  & RF, 700 trees, depth 5; F+P+T + Gemini 3072-D (video+audio); win=10, str=3, agg=last, $z$-scored
  & \textbf{0.789} & 0.051 & [0.70, 0.87] & 0.853 & 0.066 \\ \addlinespace
\textbf{Stage}
  & SGD ($\alpha$=0.01), F+T, RF-importance set (22); win=5, str=5, agg=mode, $z$-scored
  & \textbf{0.469} & 0.050 & [0.36, 0.55] & 0.695 & 0.523 \\ \addlinespace
\textbf{Stage} (relative)$^\dagger$
  & RF; P+G$_{256}$ (video+audio), curated set (31); $w$=5\,s, baseline 5\,s, stride 2\,s; $\Delta_{\text{base}}$+$\Delta_{\text{prev}}$+drift, no absolute block
  & \textbf{0.631} & 0.033 & [0.56, 0.70] & 0.845 & 0.371 \\ \addlinespace
\textbf{Detection} (relative)$^\dagger$
  & logistic regression; A, full set; $w$=5\,s, baseline 5\,s, stride 2\,s; $\Delta_{\text{base}}$+$\Delta_{\text{prev}}$+drift, no absolute block
  & \textbf{0.959} & 0.015 & [0.93, 0.99] & 0.981 & 0.031 \\ \addlinespace
\textbf{Recovery} (binary)
  & RF, 200 trees, depth 10; F+A+P + Gemini 128-D (video+audio); win=10, str=10, agg=average, $z$-scored
  & \textbf{0.735} & 0.034 & [0.62, 0.82] & 0.847 & 0.474 \\ \addlinespace
\textbf{Recovery} (3-class)
  & RF, 200 trees, depth 5; F+A+P + Gemini 768-D (video+audio); win=5, str=1, agg=mode, $z$-scored
  & \textbf{0.682} & 0.026 & [0.59, 0.77] & 0.836 & 0.328 \\
\bottomrule
\end{tabular}
\end{table*}

Table~\ref{tab:best_models} collects the best configuration for each task. Four of the six are random forests on windowed features; none is a sequence model. Across the four sweeps, window-level classifiers win 11 of the 13 detection cells, 13 of 14 stage cells, 11 of 13 recovery-binary cells and 13 of 13 recovery three-class cells. 
Where a sequence model does win, the margin is negligible—in detection from pose alone, the best GRU beats the best window-level model by 0.00002—so these are ties, not reversals. Within the 3\,s context we allowed, this differs from the within-user picture, where recurrent models dominated~\cite{liu2025nerc}; one reading consistent with this is that sequence models fit each participant's individual timing rather than structure that transfers, although we did not test this directly.
\section{Discussion}
\label{sec:discussion}

In this robot error scenario, we report three findings: the user's reaction after the robot's repair is legible, but looks like failure; the choice of representation is not the driving factor of detection; and describing behavior relative to the user's own baseline helps make the stage of a successive failure recognizable across people. We take them in turn, then what they imply for robots and for the datasets used to build them.

\textbf{Repair does not reset the user.} The recovery results describe an asymmetry. Behavior after the acknowledgment is almost never confused with behavior \textit{before} the first failure, so the recovery phase is a distinct state, not a return to baseline. Roughly a third of recovery seconds are labeled as ongoing error by the three-class model (32\%), and 47\% by the best binary model; for the median participant, it takes five seconds before a model reads the person as recovered. %; a sixth of participants never look recovered within the recording. 
The behavioral signature of failure outlasts the event that caused it. This matters for repair design. A robot that uses its own acknowledgment as the signal that the breakdown is over will, for the seconds that follow, interact with a user who still looks like someone being misunderstood. What the data support is treating recovery as its own perceptual target, monitoring the user after the repair, expecting the failure signature to persist, and letting its decay, rather than the repair action, mark the end of the episode. %\citet{liu2025successive} report that nine of their 26 participants had stopped re-engaging by the third error; the persistence we measure is the milder, and far more common, version of that disengagement.

\textbf{For detection, the representation is a deployment decision.} Facial features alone reach 0.735, a pretrained visual embedding 0.779, and the best fusion is 0.789 — a spread smaller than the confidence interval on any one of them. The choice between feature representations is therefore not about accuracy in this setting; it is about extraction cost, latency, and privacy. %Engineered features run on the device from the camera and microphone the robot already has, whereas the embedding requires streaming the user's video and speech to an external model. 
Two smaller regularities are worth carrying forward. Embeddings that include the participant's speech beat video-only embeddings in all but one comparison, so the voice channel carries information the visual stream does not duplicate. And utterance content and utterance change, the two features closest to \emph{what} the user says, sit at chance for every task. In this scenario, what people say when a robot fails does not separate failure from non-failure across people, but how they look and sound does.

\textbf{Frame of reference improves generalization.} No modality, fusion, or representation identified error stage (I, II, III) at better than F1\,$\approx$\,0.47 from absolute behavioral state. %, and the models ranked stages better than they named them, consistent with the finding of \citet{liu2025successive} that frustration-linked action units separate Error~III from Error~II but not Error~II from Error~I. 
Expressing the same features as change relative to the user's own earlier behavior raised stage identification to F1\,$\approx$\,0.62 on identical windows, and the gain survived every control we applied (vanished when labels were shifted, barely moved when seconds were shuffled within phases, and persisted when the session start was uncertain by several seconds).

The interpretation we draw is limited but useful. People differ in where their behavior starts, but differ less in how behavior moves when a robot keeps failing them, i.e., escalation behavior relative to the baseline can be a useful cross-user predictor of error stage. A model of successive failure should therefore describe the user as a departure from themselves rather than as a point in a population, which is also how a human observer reads escalation. %The same control disqualifies the obvious architectural alternative. Recurrent models that carry state across the whole session score highest of anything we trained and score exactly as well on noise; in a scripted protocol they learn the schedule, not the person (S7). We would expect any session-level model on a fixed-order HRI protocol to be exposed to this, and we would recommend the noise control as a routine check.
For a robot, this is the signal that can decide between repair policies, like re-prompting, changing strategy, or handing off to a person.

\textbf{Sequence models did not help cross-user.} Window-level classifiers won or tied on almost every modality combination across the four tasks (Section~\ref{subsec:best}), which, within the 3 s context we allowed, differs from the within-user picture in which recurrent models dominated~\cite{liu2025nerc}. We did not test why. One reading consistent with the data is that, with 24 participants, a sequence model fits each person's timing rather than a temporal structure that transfers, while a model that scores each window independently has less to overfit. Under that reading, the dataset's constraint is not its 96,253 frames, but its 24 people, and the remedy is more participants rather than longer recordings.

\textbf{Limitations.} Several factors constrain the scope of our findings. \textit{Ecological validity:} in this study, we investigated robot error and user recovery on a single scenario, with one robot, one scripted conversational failure repeated three times, in a laboratory, with Wizard-of-Oz control and 24 participants. The failures were unconditional, so the data record how people respond to a robot that keeps failing, not how effective their repair strategies are, and reactions to task or physical failures, to other platforms, or in uncontrolled settings may differ. We expect the recovery pattern and the relative-feature principle to transfer to other successive-failure settings, and the absolute numbers not to.  The recovery phase ends when the researcher re-enters the room rather than when the participant settles, so its length is set by the experimenter and averages about ten seconds. Participants counted as never recovering may simply have run out of recording, and the recovery delays we report are bounded below that ceiling. \textit{Participant diversity:} with 24 participants, the sample is demographically limited, and five participants per test fold is structurally low for reliable metric estimation. Interactions are also short, limiting the amount of data per participant and precluding longitudinal analysis. 
\textit{Temporal structure:} Reactions to compounding errors necessarily evolve over the session, and because the protocol fixes the order and approximate timing of the phases, elapsed time is itself predictive of the labels. The models receive no time or position input, and the label-shift, within-phase-shuffle and unknown-onset controls show that stage information is carried by behavior beyond session position; but the design cannot fully separate behavior that changes because of the failures from behavior that changes as a session goes on, and the own-baseline detection result depends on a baseline window the protocol guarantees to precede the first failure.
%%%%%%%%%%\textit{Detection validation:} Because the protocol fixes the order and approximate timing of the phases, elapsed time is itself predictive of the label; the models receive no time or position input, the noise control addresses the structural component, and relative features that grow with time were excluded, but the design cannot fully separate behavior that changes because of the failures from behavior that changes as a session goes on. 
Our sequence models see at most three seconds of context, chosen so that a repair decision remains available in real time. They can therefore represent change within an error instance but not escalation across instances, and our finding that they do not beat window-level models should be read within that constraint. %The best-of-sweep numbers are optimistic, which is why medians accompany them. 
\textit{Interpretability and deployment readiness:} All evaluation is offline; latency, streaming inference, and the cost of the embedding API are untested. The pretrained encoder is a black box, so we cannot say which of its input cues carry the signal, and the own-baseline relative features require a few seconds of unlabeled observation of each new user before prediction begins.

\section{Conclusion}
\label{sec:conclusion}

When a social robot fails a user three times before acknowledging them, the user's reactions are legible to a model that has never seen that user, but not evenly so. That an error is underway is recognizable at F1\,$\approx$\,0.79 from face, voice, or pose, from a pretrained audio-visual embedding, or from their fusion, with no representation reliably ahead of the others; the choice among them is a matter of cost, latency, and privacy rather than accuracy. Which error it is remains hard from absolute behavioral state, and becomes tractable only when the same features are expressed as change relative to the user's own earlier behavior, a gain that holds on identical windows and survives controls for the session's fixed structure. And the phase after the robot's repair is a state of its own: it is almost never mistaken for the pre-failure baseline, yet for the first seconds it looks like failure, and for some users it goes on looking that way. Two practices follow for robots that repair their own mistakes: treat recovery as a detection target rather than an assumption, and describe the user as a departure from themselves.

%===============================================================================

%\section*{Ethics and Privacy Statement}

%This work analyzes an existing video dataset of human reactions to robot failure, collected under an exempt IRB protocol with informed consent, debriefing, and disclosure of the scripted deception. The recordings contain participants' faces and voices; they are not released, and all reported results are aggregate. Systems that infer a user's state from behavior carry two risks we want to name. Continuous affect-adjacent monitoring is privacy-invasive, and the embedding condition additionally requires transmitting video and speech to an external service, which is a reason to prefer on-device features where accuracy is comparable, as we find it to be. Second, cross-user models trained on 24 participants from one laboratory setting will not perform equally across appearance, speech, or expressive norms, and should not be deployed as if they did. We report the demographic composition of the sample so that this limit is legible, and we frame recovery detection as a signal for adjusting a robot's own repair timing, not as an assessment of the person.

\begin{acks}
We thank Sukruth Gowdru Lingaraju for help in collecting the original dataset. We thank Rei Lee for lending a NodBot for the interactions with participants, as well as other colleagues in the lab for helpful discussions and reviewing. 
\end{acks}

%===============================================================================

\balance
\bibliographystyle{ACM-Reference-Format}
\bibliography{tese,bib}  % .bib
%%%%%%%%%%%%%%%%%%%%%%%CHANGES%%%%%%%%%%%%%%%%%%%%%%%
%\clearpage   % removed: a page break right before \end{document} can trip the tagging check

%\appendix 

%\input{sections/Appendix}
%\par
\end{document}